\pdfoutput=1
\documentclass[11pt]{article}
\usepackage[final]{acl}

\usepackage{times}
\usepackage{latexsym}
\usepackage[T1]{fontenc}
\usepackage[utf8]{inputenc}
\usepackage{microtype}
\usepackage{inconsolata}
\usepackage{graphicx}
\usepackage{booktabs}
\usepackage{amsmath}
\usepackage{multirow}
\usepackage{array}
\usepackage{float}
\usepackage{placeins}

\graphicspath{{figures/}}

\usepackage[dvipsnames]{xcolor}
\usepackage[nameinlink,capitalize]{cleveref}
\definecolor{darkblue}{rgb}{0, 0, 0.5}
\hypersetup{colorlinks=true, citecolor=darkblue, linkcolor=darkblue, urlcolor=darkblue}

\title{Sufficient Before Necessary: Redundant Visual Pathways\\ in Vision-Language Models}

\author{
  Yuanao Wang \\
  Department of Linguistics \\
  University of British Columbia \\
  \texttt{yuanaowang217@gmail.com}
  \And
  Isabel Papadimitriou \\
  Department of Linguistics \\
  University of British Columbia \\
  \texttt{isabel.papadimitriou@ubc.ca}
}

\begin{document}
\raggedbottom
\maketitle

\begin{abstract}
How do vision-language models (VLMs) use information from images? In this paper, we run a suite of interpretability experiments on three VLMs (Emu3-Chat, Janus-Pro, and Qwen2.5-VL) doing an object recognition task to investigate how information from images becomes verbalizable in models. Our primary empirical approach is patching activations between model runs with real images and model runs with a blank image. We show that earlier layer activations have sufficient visual evidence for object recognition when patched into a model with a blank image, and later layer activations have necessary visual information, where patching in blank image activations degrades the text output. We also show that this sufficiency-necessity difference arises from redundant visual evidence streams: in a real-image run, patching either the residual stream activations of the last token, or the contribution from image tokens causes little damage, while replacing both causes large degradation. Low-rank patching shows that the information that recovers the target label becomes compact in later (but not the last) layers; removing the label-readout directions sharply reduces this recovery in Janus-Pro, but not in Qwen2.5-VL or Emu3. Together, these results explain why patching and lesioning disagree in object recognition: visual evidence can be available and recoverable before the model locally depends on it, which may contribute to apparent visual underuse.
\end{abstract}

\begin{figure}[!t]
\centering
\includegraphics[width=\columnwidth, height=0.48\textheight, keepaspectratio]{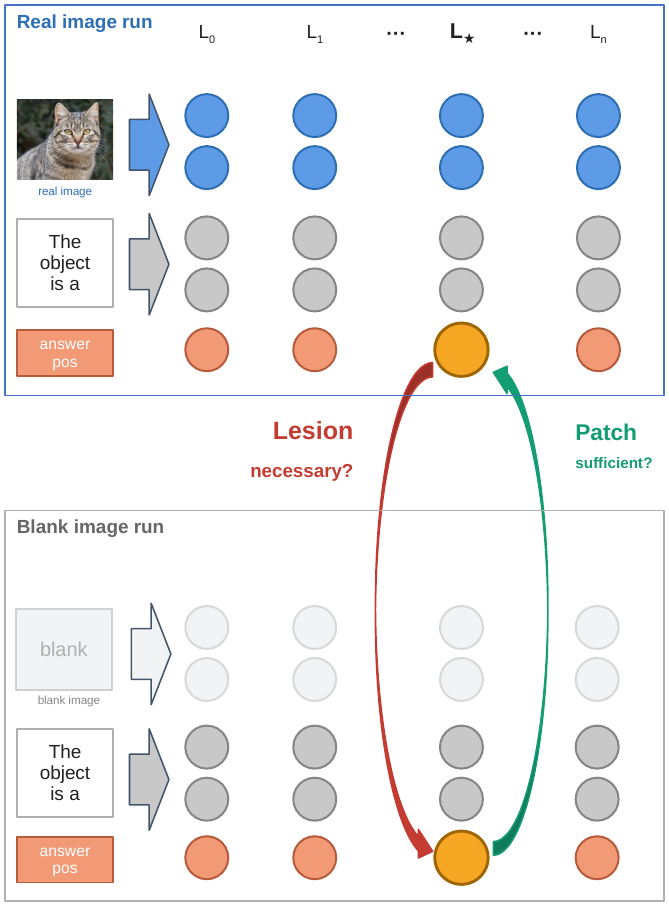}
\caption{\textbf{Overview of the patch--lesion setup.} We compare a real-image run and a blank-image run with the same prompt; circles are token states across layers (blue: image, gray: prompt, coral: answer position). At the critical layer $\ell^\star$, \emph{patching} copies the real-run answer state into the blank run to test sufficiency, while \emph{blank lesion} copies the blank-run state into the real run to test local necessity. \emph{(Image: public-domain THINGSplus image; \citealp{stoinski2024thingsplus}.)}}
\label{fig:overview}
\end{figure}

\section{Introduction}

Vision-language models (VLMs) have achieved strong performance on visual question answering, image captioning, and multimodal dialogue. Yet a growing body of work suggests that VLMs can underuse visual information: they may perform far worse than direct readouts from their own vision encoders on vision-centric tasks \citep{fu2025hidden}, and can exhibit systematic visual shortcomings \citep{tong2024eyes}. These 
findings raise a mechanistic question:
when a VLM produces an answer conditioned on an image, how, and where in the model, does visual information actually become usable for generating this answer? 

In this paper, we use a suite of interpretability tools to address these questions, and show that they provide complementary views into the mechanism of visual information use. For our experiments, we work on the simple task of image labelling: given an image of a THINGS concept \citep{hebart2019things}, and a prompt asking what is pictured, how likely is a VLM to output the correct label? We \textbf{patch} activations from a model that has seen a real image to a model that has seen a blank image, which shows us at which activations the visual information is \textit{sufficiently} well-represented to influence generation behavior. We also do the reverse patch (from a model that has seen a blank image to one that has seen a contentful image, which we call a \textbf{lesion}), where changes in visually influenced generation show us at which activations the visual information representation is \textit{necessary} (see \Cref{fig:overview}). We further ablate the effect of information coming in through the last-token residual stream versus from the value vectors of other tokens, as well as the dimensionality of the representations necessary to create our patch effects. Our comparison of three architecturally distinct VLMs (native-fusion Emu3-Chat \citep{wang2024emu3}, encoder-based Janus-Pro \citep{chen2025januspro}, and Qwen2.5-VL \citep{bai2025qwen25vl}) gives us the ability to see beyond architecture-specific effects. 

Our results show that the discordance is principled. Across all three models, visual evidence at the answer position becomes sufficient, meaning that it can be transplanted to improve a blank-image run, well before it becomes locally necessary, meaning that replacing it damages the real-image answer. By intervening on both the residual stream and the attention, we see the mechanism behind this sufficiency/necessity difference: 
visual information is redundantly recoverable through both the answer-position residual stream and future attention to image tokens.
For example, at layer 22 of Qwen2.5-VL, replacing the answer-position state or the subsequent image-token contribution to attention raises the median target rank by 1 and 1, respectively, while replacing both raises it by 896.
We further characterize how the recoverable signal is structured: at later layers, a few PCA directions recover most of the target-rank improvement achieved by a full answer-state patch, while at earlier layers little is recovered. Removing the label-readout directions from this subspace sharply reduces recovery in Janus-Pro, while most recovery survives in Qwen2.5-VL and Emu3 (\hyperref[app:label-readout]{Appendix~\ref*{app:label-readout}}). 
Attention analysis further shows that the amount of attention to image tokens is a poor guide to where visual information is recoverable (\hyperref[app:attention]{Appendix~\ref*{app:attention}}).

Activation patching, and reading its two directions as tests of sufficiency and necessity, are established methods \citep{heimersheim2024patching}; our contribution is empirical. We show that, in three VLMs, sufficiency emerges layers before local necessity, and we causally test the recovery pathways that produce this gap. Our analyses concern object-label prediction under a contrast between a real image and a control image.\footnote{Code, concept list, the THINGSplus images we use and the build/test split: \url{https://github.com/MaaadSpike/sufficient-before-necessary}.}

Our contributions are:
\begin{itemize}
  \item We show that visual evidence becomes sufficient before becoming locally necessary across three architecturally distinct VLMs, producing a consistent patch--lesion gap.
  \item We provide causal evidence that redundant recovery paths through the last-token residual stream and attention to image tokens explain this gap.
  \item We characterize 
  the compactness and routing of recoverable visual evidence throughout layers.
  \item We discuss implications for visual underuse: evidence can be present and recoverable before the model locally depends on it, so single diagnostic tools can give discordant localizations; whether this accounts for behavioral underuse remains to be tested.
\end{itemize}

\section{Background and related work}

\paragraph{Vision-language model architectures.}
VLMs differ in how image representations are connected to language models. Native-fusion models such as Emu3 and Chameleon tokenize images into discrete visual tokens and process image and text in a unified autoregressive stream \citep{wang2024emu3,chameleon2024}. Encoder-based models such as LLaVA-1.5, Janus/Janus-Pro, and Qwen2.5-VL use external vision encoders and inject image features into an LLM through connectors or projections \citep{liu2024llava15,wu2024janus,chen2025januspro,bai2025qwen25vl}. These models build on contrastive image-text pretraining, vision transformers, and discrete visual tokenization \citep{radford2021clip,zhai2023siglip,dosovitskiy2021vit,vandenoord2017vqvae,esser2021vqgan}. Prior work has also studied cross-attention and Q-Former designs \citep{alayrac2022flamingo,li2023blip2,karamcheti2024prismatic,laurencon2024whatmatters}. 

\paragraph{Mechanistic interpretability in VLMs.}
Our methods build on causal tracing and activation patching in language models \citep{meng2022rome,vig2020causal, geiger2021causal, geiger2024finding, geiger2025causaljmlr, wu2023interpretability, arora2024causalgym}, including methodological studies of how patching metrics and corruption choices shape localization conclusions \citep{zhang2024patching,heimersheim2024patching}, the residual-stream framework \citep{elhage2021transformer,vaswani2017attention}, and circuit-level analysis \citep{geva2023dissecting,conmy2023acdc,wang2023interpretability,hanna2023greater, merullo2024circuit}. 
In VLMs, recent studies have studied how object-specific tokens causally affect identification \citep{neo2025}, how cross-attention VLMs localize object detection \citep{golovanevsky2025notice}, and how token types causally affect outputs \citep{li2025fcct}. 
Recent work on cross-modal information flow in encoder-based VLMs identifies a multi-stage integration process culminating in late layers \citep{zhang2024crossmodal}, and attention-head-level analyses identify the specific heads that carry image-to-text information during visual question answering \citep{kim2025attnheads}.
\citet{kaduri2025whats} use attention knockout to show that query-text tokens hold global image information: a model still produces descriptive answers when its generated tokens are blocked from attending to image tokens directly, and image-to-text transfer is concentrated in the middle layers. \citet{cohen2025performance} patch image-token states between entities and find that information from image tokens reaches later positions only in middle-to-deep layers, leaving few layers for subsequent reasoning.
 A complementary line of work studies the geometry of multimodal embedding spaces, including the persistent modality gap between image and text representations \citep{liang2022mindgap, tyshchuk2023isotropy}, and connects to broader efforts to decompose neural representations into interpretable features via sparse dictionary learning \citep{bricken2023monosemanticity,cunningham2023sae, papadimitriou2025linear}.
Our work differs by separating sufficiency from necessity through distinct interventions and by explaining their disagreement via redundancy.

Most similar to our empirical concerns is work on the `narrow gate' by \citet{serra2024narrowgate}, who argue that native multimodal models such as Chameleon and Emu3 transfer visual semantics through localized post-image gate tokens such as \texttt{[EOI]}, while non-native models rely on distributed communication. We extend their approach with interventions across layers, tokens, and representational dimensions, to form a more complete picture of the sufficiency and necessity of visual information. 

\paragraph{Self-repair and redundancy in neural networks.}
Prior work has shown that transformer language models exhibit self-repair: ablating an attention component triggers compensatory responses from other components or backup heads 
\citep{mcgrath2023hydra, rushing2024selfrepair, wang2023interpretability}.
Our analyses extend self-repair from within-attention head backup to redundancy across structurally heterogeneous pathways, and tie it to the depth schedule of local necessity.

\paragraph{Visual underutilization.}
Behavioral work analyzing where VLMs get information \cite{hua2026source} suggests that VLMs can underuse visual information despite strong vision encoders \citep{fu2025hidden,tong2024eyes}, and studies have argued that this gap arises because VLMs map nameable visual entities to language-space semantic labels and bypass direct visual comparison \citep{shahgir2026words}. Our work seeks to explain how visual information is transferred, to understand why different behavioral measures indicate underuse. 

\section{Experimental Setup}

\subsection{Models}
We compare three VLMs: Emu3-Chat \citep{wang2024emu3}, Janus-Pro \citep{chen2025januspro}, and Qwen2.5-VL \citep{bai2025qwen25vl}. \Cref{tab:models} summarizes their architectural differences.

\begin{table}[t]
\centering
\small
\begin{tabular}{llll}
\toprule
Model & Fusion type & Visual input & Layers \\
\midrule
Emu3-Chat & native & VQ tokens & 32 \\
Janus-Pro & encoder-based & SigLIP features & 30 \\
Qwen2.5-VL & encoder-based & ViT features & 28 \\
\bottomrule
\end{tabular}
\caption{Models studied in this work. Emu3 is a native autoregressive VLM, while Janus-Pro and Qwen2.5-VL inject external vision-encoder features into an LLM.}
\label{tab:models}
\end{table}

\begin{figure*}[!t]
\centering
\includegraphics[width=0.98\textwidth]{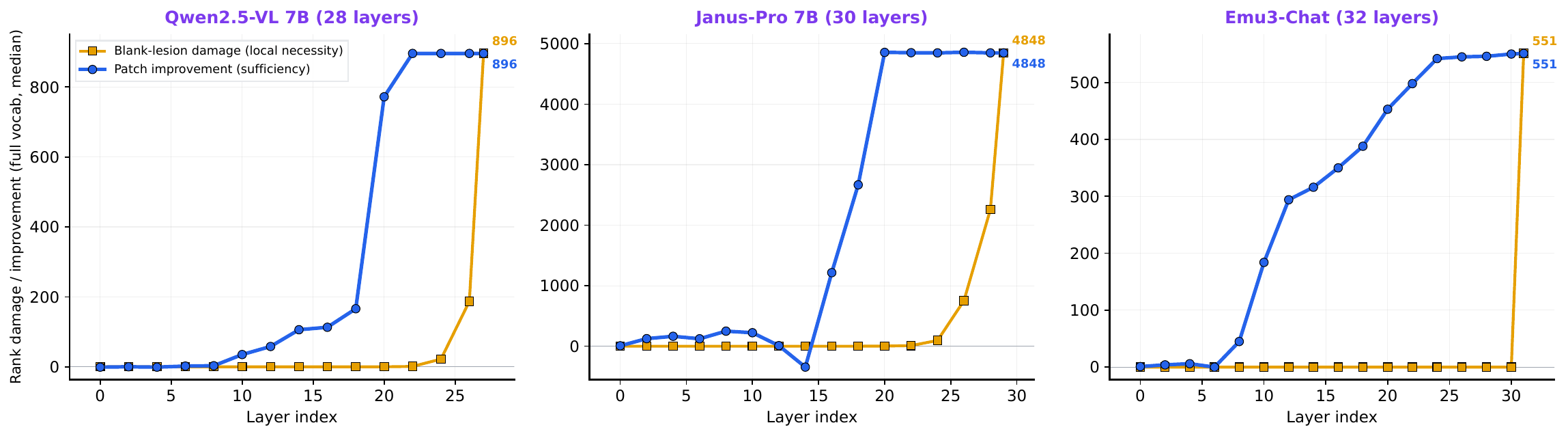}
\caption{Experiment 1 results. Answer-position \emph{patch} improvement (sufficiency) and \emph{blank-lesion} damage (local necessity), as raw full-vocabulary rank change (median). Patch improvement rises earlier than lesion damage, showing that visual evidence becomes sufficient before it is locally necessary. Each panel uses its own $y$-axis scale, since peak magnitudes differ across models. Negative values mean that the intervention moves the target rank in the opposite direction; for example, patching Janus-Pro's answer state at L14 worsens the target rank (see \hyperref[app:controls]{Appendix~\ref*{app:controls}}). Note that, at the last layer, the rank improvement and damage values are the same: since we are patching the activation that produces the logits, we are essentially turning the blank model into the image model and vice-versa, so the improvement or damage is just the difference in rank between the blank and the image model runs.}
\label{fig:patch-lesion}
\end{figure*}

\subsection{Task, data, and model inputs}

Across our interventions, we use the same task and model inputs: images of THINGS object concepts \citep{hebart2019things}, taken from the public-domain THINGSplus image set \citep{stoinski2024thingsplus} and downscaled to $512{\times}512$ pixels, along with an object recognition question (``What is the main object in this image? Answer with one word only.'') 
The only cross-model differences are the native template wrappers defined by each model's creators. We also re-run answer-position patching (but not lesioning or Experiments 2--3) with an alternative completion-style prompt (\hyperref[app:prompt]{Appendix~\ref*{app:prompt}}): late-layer patch improvement remains large across prompts, while early-to-middle layers are prompt-sensitive.

Each model is also run with a control blank image, a fully white image with every pixel set to RGB $(255,255,255)$, and the same prompt as for the real image. The white image is not an empty input: the models read it as ``paper'' (Emu3), ``None'' (Janus-Pro) or ``air'' (Qwen2.5-VL), and never rank the target label first (\Cref{tab:control-predictions}). It serves as a contrast that removes object information while keeping the input format; \hyperref[app:controls]{Appendix~\ref*{app:controls}} repeats the answer-position patching and lesioning analyses of Experiment~1 with mid-gray and Gaussian-noise controls. 

\subsection{Dependent variable}
The main variable that we measure across all experiments is the ranking, in the language model output vocabulary, of the correct label for the image at the final input-token position of the prompt (henceforth the `answer position'), whose logits predict the first answer token. That is, if we provide an image of a cat, and a prompt asking ``What is the main object in this image? Answer with one word only:'', we measure where the ``cat'' token is ranked in the model's logits at this position. 

Since our experiments are largely interventions, the variable of interest is usually the difference in rank: how much did our intervention \textit{change the rank} of the correct label token? 
We use the subset of 140 (out of 165) concepts in THINGS which can be represented as a single token in all three tokenizers of the models that we use and have a THINGSplus image, and provide more details in \hyperref[app:details]{Appendix~\ref*{app:details}}.  Throughout, we aggregate these rank differences across concepts using the median rather than the mean (and report confidence intervals bootstrapped over the median), since vocabulary ranks are heavily right-skewed (a few failure cases have very high numbers), and the median is a more robust summary for ordinal, long-tailed data of this kind.

\subsection{Activation Patching}
The primary empirical tool that we use for our experiments is activation patching \citep{meng2022rome}: giving a model two different inputs, copying over an internal activation from one run to the other, and seeing how the model we intervened on changes behavior given that new activation. 

The inputs that we contrast and intervene between are the same in our experiments: we run a model on an image of a THINGS concept followed by a captioning prompt (``What is the main object in this image? Answer with one word only''), and the same model on an all-white image followed by the same captioning prompt. 

We describe the specific positions and methods of intervention within each experiment's section. 

Throughout, we use two terms in a local, intervention-specific sense. Visual evidence is \emph{sufficient} at a given layer and position if copying the real-image state there into the blank-image run improves the target label's rank; it is \emph{locally necessary} if the reverse replacement, copying the blank-image state into the real-image run, worsens it. These terms describe the effect of one intervention at one site, not the order in which a model extracts question-relevant information. Experiments~1 and~2 replace states or attention contributions with their counterparts from the other run, whereas Experiment~3 adds a projected real-minus-blank difference to the blank state. The setup of each experiment is given at the start of its section.

\section{Experiment 1: Patching and lesioning visual information}
\label{sec:patch-lesion}

\paragraph{Main result: Visual evidence becomes sufficient before it becomes locally necessary.} Patching answer-position activations from a real-image run into a blank-image run improves the target rank from the middle layers onward, while lesioning (patching from a blank-image run to a real-image run) causes substantial damage only in the last layers (\cref{fig:patch-lesion}).

\begin{figure*}[!t]
\centering
\includegraphics[width=0.98\textwidth]{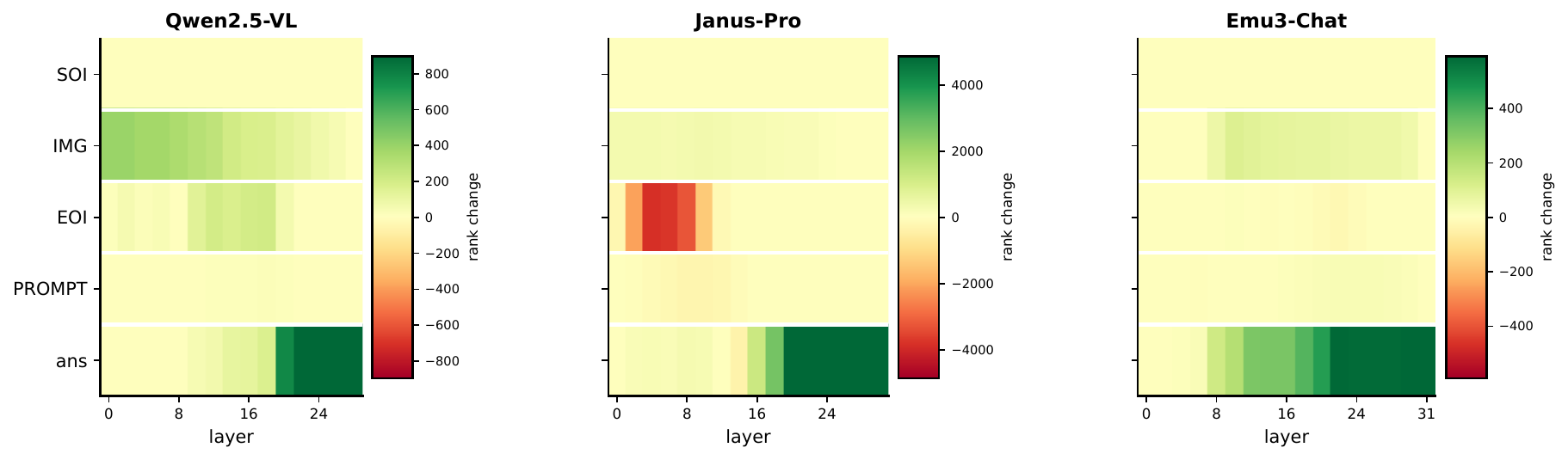}
\caption{Experiment 1 results across tokens. Rows aggregate token positions into semantic roles: start-of-image (SOI), image tokens (IMG), end-of-image (EOI), post-image prompt tokens (PROMPT), and the answer position (ans). Color indicates median target-rank change under real-to-blank patching. The answer-position row recapitulates the main patching pattern, while image-token and structural roles show model-specific recoverability and portability. Color scales are model-specific; comparisons should focus on token/layer patterns rather than absolute color intensity across models. We don't visualize system prompt tokens, as they had little effect. The Emu3 panel uses 19 concepts (\hyperref[app:details]{Appendix~\ref*{app:details}}).}
\label{fig:tokenrole}
\end{figure*}

\paragraph{Setup.}
For the first experiment, we patch the answer-position activations: the activations at the last token position of the prompt, where the output of the model would be the single-token answer to the captioning prompt. Let $h^{\mathrm{ans}}_\ell$ denote the hidden state at the answer position in layer $\ell$. We run each model on the real image and on the blank image. \emph{Answer-position patching} tests sufficiency: we replace the answer-position state in the blank-image run with the corresponding state from the real-image run and continue the forward pass, with patch improvement
\begin{equation}
\Delta_{\mathrm{patch}}(\ell) = r_{\mathrm{blank}} - r_{\mathrm{patch}(\ell)},
\end{equation}
where positive values indicate improved target rank. \emph{Blank lesion} tests necessity: we instead replace the answer-position state in the real-image run with the corresponding state from the blank-image run, with lesion damage
\begin{equation}
\Delta_{\mathrm{lesion}}(\ell) = r_{\mathrm{lesion}(\ell)} - r_{\mathrm{real}},
\end{equation}
where positive values indicate worse target rank. We use blank-image state replacement because it is closer to a valid model activation than artificial ablation; as with all causal interventions, this can move hidden states away from natural forward-pass trajectories, though blank-image replacement reduces this shift. We call this \emph{local necessity} because the intervention tests whether a specific answer-position state at a specific layer is required, not whether visual information as a whole is necessary.

\paragraph{Results.}
\Cref{fig:patch-lesion} compares patch improvement (how much patching improves the rank of the correct answer in the blank image run) and blank-lesion damage (how much lesioning decreases the rank of the answer in the image run) at the answer position: the activations at the last token position of the prompt.

The patch line (blue, circles) shows how much the answer-position activations increase the correct answer's output rank. Patching shows where visual information becomes \textit{sufficient}: if the rank improvement is high this means that, in a run where the input is a blank image, patching the one activation in the answer position gives sufficient information about the image to rank its answer highly. Across all models, visual information is available at the answer position relatively early, at around the layer midpoint in Qwen and Janus, and earlier in Emu3. 

The lesion line (orange, squares) shows how much the activations from the blank-image run decrease the correct answer's output rank. Lesioning shows where visual information is \textit{necessary}: if the rank decreases by patching in the blank-image activation, this means that the visual information is not fully available by other means starting at this layer, and the model relies on the information in the lesioned activation to get the answer. Across models, lesion damage stays small until the last few layers (bootstrap CIs in \Cref{tab:control-exp1}). In Emu3, median lesion damage is zero until the very last layer, meaning that visual information is distributed and accessible to the answer position throughout the whole model. 

This asymmetry shows that visual evidence becomes \emph{sufficient before it becomes necessary}. Pre-final answer-position states can already improve a blank-image run, but the real-image run does not yet locally depend on those states. The timing of sufficiency onset differs by architecture, consistent with native-fusion models placing visual tokens directly in the autoregressive stream while encoder-based models require intermediate layers to make injected features usable, but the gap between sufficiency and necessity is consistent across the three models we study. The gap also holds across control images: with white, mid-gray and Gaussian-noise controls, patching reaches its onset threshold before lesioning in all three models; the patch onset shifts by at most one sampled layer across controls and the lesion onset does not change within a model, although smaller lesion effects can appear earlier, particularly for Janus-Pro under noise (\hyperref[app:controls]{Appendix~\ref*{app:controls}}, \Cref{fig:control-images}).

Looking beyond the answer position, we map the effect of activation patching throughout the whole input stream in \Cref{fig:tokenrole}. For readability, we average the patch rank effects across tokens with the same role, leaving us with 5 slots: the start-of-image token (SOI), image tokens (IMG), the end-of-image tokens (EOI), the prompt tokens (PROMPT), and the answer position token (ans, which corresponds to the blue lines in \Cref{fig:patch-lesion}), with more complete figures in \hyperref[app:tokenlayer]{Appendix~\ref*{app:tokenlayer}}. 

\begin{figure*}[!t]
\centering
\includegraphics[width=0.98\textwidth]{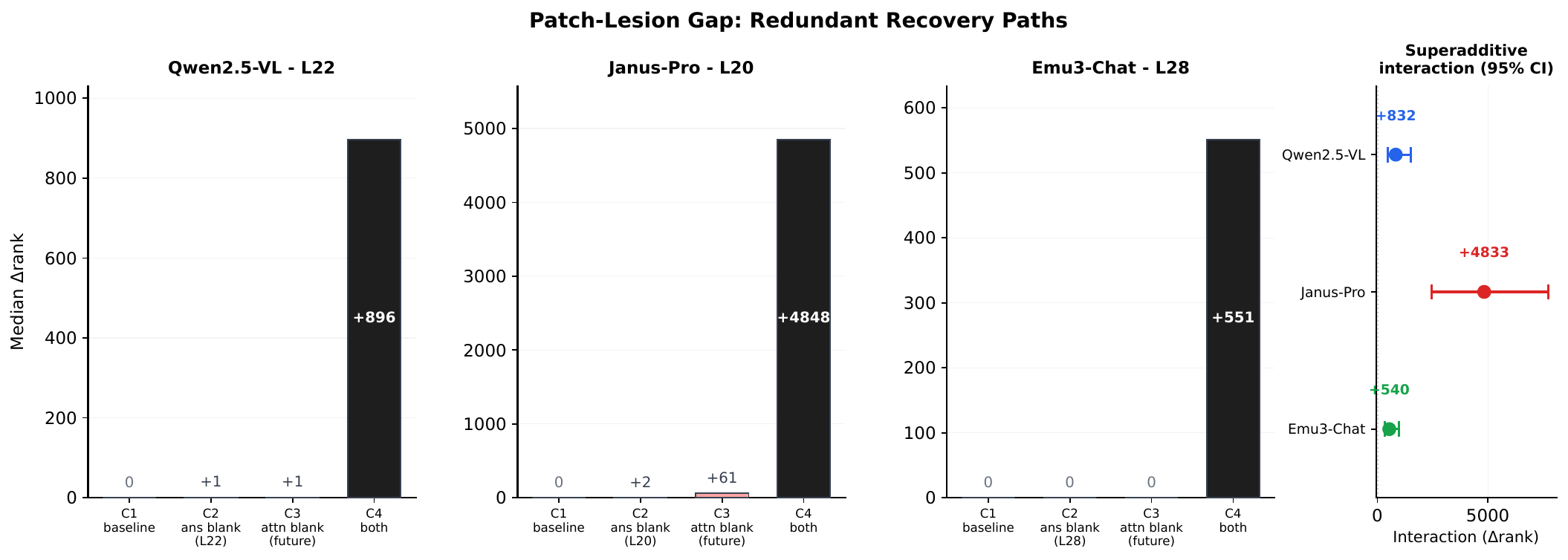}
\caption{Experiment 2 results. At the critical patch-lesion gap layer of each model (\hyperref[app:details]{Appendix~\ref*{app:details}}), answer-only and future-attention-only interventions cause little damage, but applying both causes large rank degradation. Values are median $\Delta$rank damage.}
\label{fig:recovery}
\end{figure*}

Overall, we see that across models usable, verbalizable visual information is concentrated in the answer-position activations, rather than any one image token, or the start-/end-of-image tokens. The effect of other tokens varies between models. Variable amounts of visual information are recoverable from image tokens, with Qwen showing a clean pattern of image tokens being useful until the information moves to the answer position \citep[similar to patterns of syntactic information being patchable in the source of a syntactic effect in early layers, and in the affected output in later layers;][]{arora2024causalgym, kallini2024mission}. Of note are also the negative effects of EOI matching in Janus-Pro (meaning that patching the EOI token of an image run into a blank run pushes the correct answer further down the vocab ranking), suggesting that these tokens act as context-dependent routing or boundary carriers rather than uniformly portable visual-content vectors. Image tokens affect answer output despite receiving little attention from the answer position (\hyperref[app:attention]{Appendix~\ref*{app:attention}}). 

Together, the asymmetry between sufficiency and necessity, along with the distributed recoverability of visual evidence despite low attention to image tokens, motivates the redundancy hypothesis tested next: why can a state be sufficient yet not locally necessary?

\section{Experiment 2: Are visual information paths redundant?}
\label{sec:recovery}

\paragraph{Main result: Visual information is redundantly available through the residual stream and attention.} 
Both the residual stream of the answer position, and the information entering the stream through attention, are rich in visual information. This redundancy explains why the activations in the answer position are sufficient but not necessary for verbalizing visual information. 

\begin{figure*}[!t]
\centering
\includegraphics[width=0.98\textwidth]{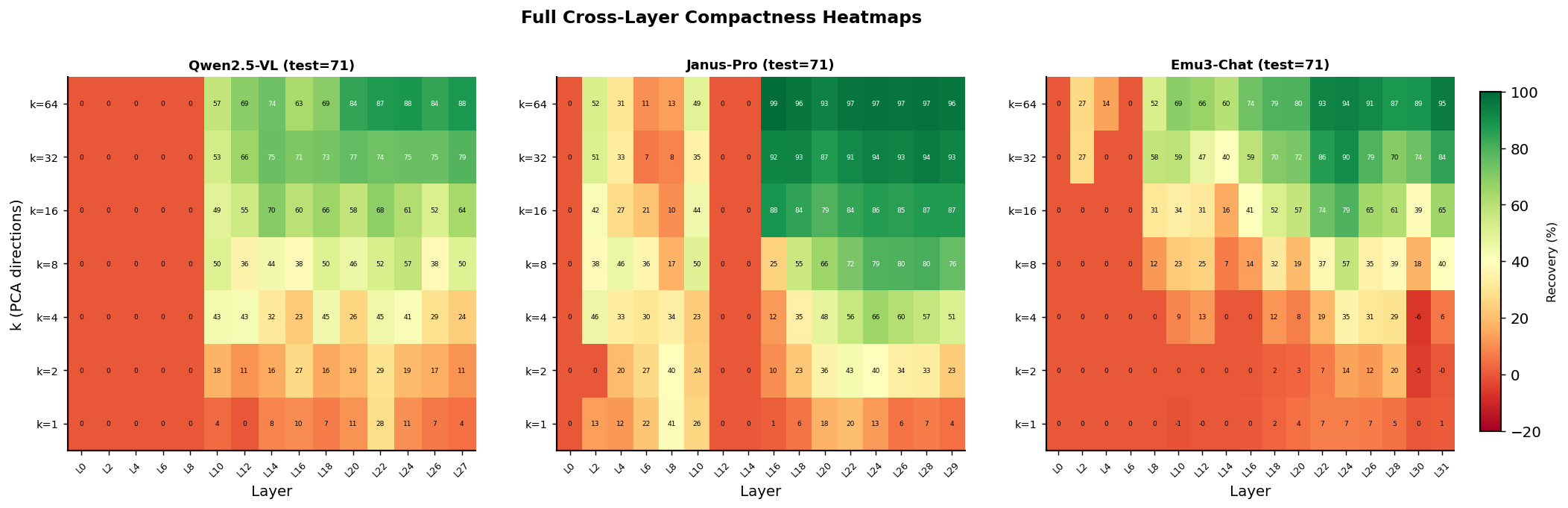}
\caption{Experiment 3 results. Cross-layer compactness heatmaps. Each cell reports recovery percentage (how much of the rank improvement of a full answer-state patch at the same layer is recovered) for a given PCA subspace size $k$ at a given layer. Janus-Pro is comparatively compact (high recovery at small $k$); Qwen2.5-VL is more diffuse; Emu3 shows no early compactness under the instruction prompt: $k{=}8$ recovery is 0\% in early layers, peaks in the middle-to-late layers (at L24), and is lower in the last layers, indicating that its recoverable visual signal becomes compact only in later layers rather than being integrated from the first. All results use 71 test concepts and 69 build concepts for PCA directions.}
\label{fig:compactness}
\end{figure*}

\paragraph{Setup.}
To test whether the patch-lesion gap arises from redundant recovery paths, we take the layer $\ell^\star$ where the difference between patch and lesion interventions is largest (see \Cref{fig:patch-lesion}; for Emu3, where the gap is nearly flat from L24 to L30, we use L28, see \hyperref[app:details]{Appendix~\ref*{app:details}}), and intervene on two pathways:
(i) the current answer-position residual state at layer $\ell^\star$, and (ii) the future attention-mediated recovery from image tokens at layers $j > \ell^\star$. Intervening on these two pathways gives us 4 lesion intervention conditions to do on a real image-run:
\begin{itemize}
  \item \textbf{C1 (baseline):} unmodified real-image forward pass.
  \item \textbf{C2 (answer-state only):} replace $h^{\mathrm{ans}}_{\ell^\star,\mathrm{real}}$ with the corresponding blank-image state $h^{\mathrm{ans}}_{\ell^\star,\mathrm{blank}}$; downstream layers run normally.
  \item \textbf{C3 (future-attention only):} for each layer $j > \ell^\star$, replace the contribution to the answer-position attention output that comes from image-token values with the corresponding contribution computed from the blank-image run, while leaving attention to non-image (text and structural) tokens unchanged.
  \item \textbf{C4 (both):} apply C2 and C3 simultaneously.
\end{itemize}
For each concept $c$ we compute $\Delta_{X,c} = \mathrm{rank}_{X,c} - \mathrm{rank}_{C1,c}$ for $X \in \{C2, C3, C4\}$, so that each concept serves as its own baseline, and define the per-concept superadditive interaction $I_c = \Delta_{C4,c} - \Delta_{C2,c} - \Delta_{C3,c}$. We summarize each quantity by its median across the $n{=}71$ test concepts and obtain 95\% confidence intervals by nonparametric bootstrap over concepts (10{,}000 resamples, percentile method).
If the two pathways are redundant at $\ell^\star$, then $\Delta_{C2}$ and $\Delta_{C3}$ should both be small, while $\Delta_{C4}$ and $I$ should be large.

\paragraph{Results.}
\Cref{fig:recovery} shows the result of all 4 conditions on the three models. For Qwen2.5-VL at L22, answer-state blanking alone causes $\Delta$rank $=+1$, future-attention blanking alone causes $+1$, but both together cause $+896$; the interaction is $+832$ (computed within each concept, so it does not equal the difference of the medians shown) with 95\% CI $[+459,+1522]$. Janus-Pro at L20 shows $+2$, $+61$, and $+4848$ damage, with interaction $+4833$ and 95\% CI $[+2466,+7741]$. Emu3 at L28 shows $+0$, $+0$, and $+551$ damage, with interaction $+540$ and 95\% CI $[+326,+987]$. Means, medians and the per-concept sign of $I$ are reported in \Cref{tab:interaction-summary}.

Thus, neither pathway alone is necessary at the critical layer, because the other pathway can recover visual information. When both are removed, the target rank degrades sharply. This explains why patching and lesion diverge: patching reveals that the answer-position state carries sufficient visual evidence, while removing that state leaves future image-attention recovery intact, masking the local necessity of the answer-position route. We also test this pattern on neighboring layers (Qwen L20/L24, Janus-Pro L18/L22, and Emu3 L26/L30), to demonstrate that it is not an artifact of a single layer (\Cref{tab:neighbor-recovery}). \hyperref[app:prefixsuffix]{Appendix~\ref*{app:prefixsuffix}} extends these interventions to contiguous windows of layers. 

\begin{table}[!t]
\centering
\small
\setlength{\tabcolsep}{4pt}
\begin{tabular}{llrrrr}
\toprule
Model & Layer & Ans & Fut & Both & Int. \\
\midrule
Qwen2.5-VL & L20 & 0 & 143 & 896 & 527 \\
Qwen2.5-VL & \textbf{L22} & \textbf{1} & \textbf{1} & \textbf{896} & \textbf{832} \\
Qwen2.5-VL & L24 & 22 & 0 & 896 & 890 \\
\midrule
Janus-Pro & L18 & 0 & 1254 & 4848 & 2440 \\
Janus-Pro & \textbf{L20} & \textbf{2} & \textbf{61} & \textbf{4848} & \textbf{4833} \\
Janus-Pro & L22 & 10 & 7 & 4848 & 4770 \\
\midrule
Emu3 & L26 & 0 & 0 & 551 & 537 \\
Emu3 & \textbf{L28} & \textbf{0} & \textbf{0} & \textbf{551} & \textbf{540} \\
Emu3 & L30 & 0 & 0 & 551 & 549 \\
\bottomrule
\end{tabular}
\caption{Neighboring-layer robustness for the 2$\times$2 recovery intervention. Ans, Fut, and Both are median $\Delta$rank damage across concepts; Int.\ is the median per-concept interaction $I_c$, which is computed within each concept and therefore need not equal the difference of the columns to its left. Bold rows indicate the critical gap layer. The interaction is consistently large across neighboring layers.}
\label{tab:neighbor-recovery}
\end{table}

\section{Experiment 3: How compactly represented is visual information?}
\label{sec:compactness}

\paragraph{Main result: The label-relevant difference is compact in later layers.} At the sampled layer with the highest $k{=}8$ recovery in each model, eight PCA directions recover a majority of the target-rank improvement achieved by a full answer-state patch at that layer, and compactness peaks in middle-to-late layers. How much of this recovery depends on the labels' readout directions differs by model.

\paragraph{Setup.}
To measure compactness, we compute real-minus-blank answer-state differences,
\begin{equation}
\Delta h_\ell = h^{\mathrm{ans}}_{\ell,\mathrm{real}} - h^{\mathrm{ans}}_{\ell,\mathrm{blank}},
\end{equation}
and fit PCA directions on a build set. On a held-out test set, we construct a rank-$k$ patch by projecting the real-minus-blank difference onto the top-$k$ directions and adding it to the blank state, with recovery
\begin{equation}
\mathrm{Recovery}(k)=\frac{r_{\mathrm{blank}}-r_k}{r_{\mathrm{blank}}-r_{\mathrm{full}}}.
\end{equation}
Higher recovery at smaller $k$ indicates that the recoverable visual signal is more compact. Here $r_{\mathrm{full}}$ is the rank after patching the full real-image answer state at the same layer; when this full patch does not improve the target rank, we set recovery to 0. PCA directions are fit to mean-centered differences, so they capture variation across concepts rather than the average real-minus-blank shift; the patch itself projects the uncentered difference, so the part of the average shift that lies in the subspace is also transferred. Because the control image and the prompt are identical across concepts, the blank-image state is the same for every concept, so the PCA directions cannot reflect prompt or format variance shared by all runs (\hyperref[app:scaffold]{Appendix~\ref*{app:scaffold}}).

\paragraph{Results.}
\Cref{fig:compactness} shows full cross-layer compactness heatmaps across all sampled layers and PCA subspace sizes. Janus-Pro is most compact at L28, reaching 80\% recovery at $k=8$ and 97\% at $k=64$ ($k=8$ recovery stays at 79--80\% from L24 to L28), suggesting a relatively compact recoverable signal. Qwen2.5-VL is most compact at L24, reaching 57\% at $k=8$ and 88\% at $k=64$, indicating a more diffuse signal. Emu3 is most compact at L24, reaching 57\% at $k=8$ and 94\% at $k=64$, matching Qwen2.5-VL at $k=8$ and lying between Janus-Pro and Qwen2.5-VL at $k=64$. Notably, the two encoder-based models (Janus-Pro and Qwen2.5-VL) sit at opposite ends of this range, so compactness does not follow the native-versus-encoder distinction. Emu3 shows no early compactness: $k=8$ recovery is 0\% through L6, rises to its peak at L24, and is lower in the final layers (18--40\% at $k=8$ from L26 to L31). Its recoverable signal thus becomes compact only in middle-to-late layers, indicating that native fusion does not by itself imply early-integrated visual structure.

\paragraph{Relation to label readout directions.} Because the answer-position state must eventually point toward the answer token, low-rank recovery could simply reflect the labels' output directions. We test this by projecting the span of all label readout directions (unembedding rows scaled by the final-norm weight, for every surface form of all 140 labels) out of the PCA subspace before patching (\hyperref[app:label-readout]{Appendix~\ref*{app:label-readout}}, \Cref{tab:pca-unembed}). In Qwen2.5-VL and Emu3 most recovery survives at the tested middle-to-late layers: at their peak compactness layer (L24), $k{=}8$ recovery drops only from 57\% to 44\% (Qwen2.5-VL) and from 57\% to 46\% (Emu3). In Janus-Pro, removing the label-readout span sharply reduces recovery: at its peak compactness layer (L28), $k{=}8$ recovery drops from 80\% to $-3\%$, and at L24 from 79\% to 17\%, even though only 19--26\% of the PCA subspace lies inside the label span. Low-rank recovery in Janus-Pro's later layers therefore depends largely on label readout directions, whereas in Qwen2.5-VL and Emu3 it mostly does not.

These compactness differences characterize the representational substrate over which the redundancy mechanism operates. PCA itself is a conservative measure of dimensionality: specific information can be represented in a low-dimensional subspace that does not correspond to the highest-variance dimensions in the data. 
Our PCA-based compactness analysis connects to work decomposing visual representations into interpretable, text-aligned directions \citep{gandelsman2024interpreting} and characterizing the linear structure of vision-language embedding spaces \citep{papadimitriou2025linear}.

\section{Discussion}

\noindent\textbf{A unified picture.} Our findings suggest the following process. First, architecture is associated with different sufficiency timing and compactness profiles: native-fusion Emu3 shows early recoverability, while encoder-based Janus-Pro and Qwen2.5-VL become recoverable later. The earlier recoverability of Emu3 may reflect a format-readability difference: because Emu3 represents images as discrete tokens in the same autoregressive stream, its visual states may already be in a form usable by downstream language-model computation. In contrast, encoder-based visual features in Janus-Pro and Qwen2.5-VL may require several layers of transformation before becoming readable at the answer position, consistent with evidence that visual features in encoder-based VLMs are progressively mapped into the language model's feature space over middle layers \citep{venhoff2025mapping}. We treat this as an explanatory hypothesis suggested by the architecture contrast, not as a causal conclusion. Second, visual evidence becomes sufficient (recoverable via patching) before the model locally depends on it, because redundant pathways (the answer-position residual stream and future attention to image tokens) can each independently carry the visual signal. Third, this redundancy delays local necessity: earlier layers still have enough downstream computation to recover visual information from alternate pathways. Fourth, when redundancy is exhausted in late layers, visual evidence finally becomes locally necessary.

\noindent\textbf{Implications for interpretability.} Our results show why patching, lesion, attention, and representation geometry must be interpreted together, rather than in isolation. Patching tests sufficiency, lesion tests necessity, and redundancy can make the two disagree at intermediate layers. Attention suggests possible routing paths, but does not determine whether attended information is usable or locally necessary. In object recognition, this explains why the diagnostics disagree: evidence can be recoverable without being locally necessary. Whether the same mechanism contributes to behavioral visual underuse remains to be tested. Combining multiple diagnostic tools gives a fuller picture of cross-modal information flow than any single intervention alone.

\noindent\textbf{Implications for VLM design.} Improving a VLM's visual behavior may require more than a stronger vision encoder. If visual features are not represented in a form usable at the answer position, or if attention routing does not commit them at the right time, the LLM may still underuse visual information despite having access to it.

\section{Conclusion}

We studied when and how visual information becomes usable for language-side decisions in VLMs. Across native-fusion Emu3 and encoder-based Janus-Pro and Qwen2.5-VL, visual evidence at the answer position becomes sufficient before it becomes locally necessary. A 2$\times$2 recovery intervention shows that this gap arises from redundant pathways through the answer-position residual stream and future attention to image tokens. Low-rank patching shows that the label-relevant difference becomes compact in later layers; removing the label-readout span sharply reduces this recovery in Janus-Pro, while most recovery survives in Qwen2.5-VL and Emu3. In object recognition, single diagnostic tools can therefore give misleading localizations under redundancy; whether redundant, late-committed routing also underlies behavioral visual underuse is a question for future work.

\section*{Limitations}

First, our main dependent variable is the rank of a single correct token in the logits right after our question prompt, rather than any sort of free-form generation. Our results therefore only reflect this simple one-token case, and not necessarily a more general generation process. A second (and related) limitation is that we only test on an object recognition task answerable with a single token. Building these insights to pertain to more complicated vision-language tasks like OCR, compositional reasoning, or multi-step VQA would be a very useful next steps. Third, we only compare three representative VLMs, and so we cannot make clear claims about how architecture or training relates to the processes we describe. Fourth, the token-role analysis patches one image token at a time; joint interventions over groups of image tokens are computationally expensive and remain future work. Fifth, activation patching and lesion can move hidden states away from natural forward-pass trajectories; blank-image state replacement reduces but does not eliminate this distribution shift. Sixth, our 2$\times$2 recovery intervention is centered on each model's critical patch-lesion gap layer and its immediate neighbors, so it explains the largest gap rather than providing a full redundancy map over all layers. Seventh, low-rank subspace patching fits PCA on mean-centered real-minus-blank differences, so its directions capture variation across concepts rather than the shared shift (\Cref{sec:compactness}). Eighth, all build/test splits use a fixed random seed; the 2$\times$2 recovery results report bootstrap confidence intervals across 71 concepts, providing within-split variance estimates, while cross-split variance is left for future work. Ninth, THINGSplus images show a single, centered object, which limits generalization, especially for the low-rank analysis. Tenth, our conclusions concern object-label prediction under a contrast between a real image and a control image; the answer-position analyses of Experiment~1 are repeated with three control images, but Experiments~2 and~3 use only the white control, and the prompt check (\hyperref[app:prompt]{Appendix~\ref*{app:prompt}}) covers answer-position patching only. Finally, label readout directions are defined through the final normalization and unembedding, so at intermediate layers they only approximate how a state will eventually be read out.

\section*{Acknowledgments}
We thank the anonymous reviewers and the area chair for their constructive feedback.
We used AI assistants (Claude and ChatGPT) to help write code for the camera-ready control experiments and to draft and edit text; all experiments, analyses and claims were checked by the authors.

\bibliography{custom}

\appendix
\clearpage

\section{Prompt Validation}
\label{app:prompt}

We validate our prompt choices in two ways. First, the late-layer onset of patch improvement in Janus-Pro and Qwen2.5-VL could in principle be an artifact of their instruction-tuned prompt template. Second, because Emu3-Chat is instruction-tuned, we use the same instruction prompt for it as for the other two models rather than a completion-style prompt, and we verify that this choice is principled. To address both, we re-run answer-position patching on the test split (71 concepts) under two prompts for each model:
\begin{itemize}
  \item Native instruction-tuned prompt: \texttt{``What is the main object in this image? Answer with one word only.''}
  \item Completion prompt: \texttt{``The object is''}.
\end{itemize}

\noindent\textbf{Results.} Table~\ref{tab:prompt-robustness} summarizes the results. Late-layer patch improvement remains large under both prompts, although its magnitude is prompt-sensitive in Qwen2.5-VL and Emu3. Only answer-position patching was re-run; lesioning and Experiments~2--3 use the instruction prompt only. For Janus-Pro at L20/L24/L29, median patch improvement is $\{+4856,+4848,+4848\}$ under the native prompt and $\{+6176,+7158,+7160\}$ under the completion prompt; under each prompt it approaches the median target rank on the blank image (4901 and 7163), so the difference in magnitude reflects the different starting ranks. Early-to-mid layer behavior is prompt-sensitive: with the completion prompt, Janus-Pro shows negative patch improvement at L10 ($-410$) and L16 ($-1262$), consistent with the view that early-layer answer-position states encode prompt-conditional routing rather than visual content. For Emu3, the completion-style prompt produces substantial answer-position patch improvement in the earliest layers (L4: $+270$), whereas the instruction prompt does not ($+6$), so early-layer effects are prompt-sensitive here as well. Because Emu3-Chat is instruction-tuned, we use the instruction prompt for Emu3 throughout the main text.

\begin{table}[!htbp]
\centering
\small
\setlength{\tabcolsep}{4pt}
\begin{tabular}{llrr}
\toprule
Model & Layer & Native & Completion \\
\midrule
\multirow{5}{*}{Qwen2.5-VL}
 & L10 patch $\Delta$ & $+35$ & $+857$ \\
 & L16 patch $\Delta$ & $+113$ & $+1126$ \\
 & L20 patch $\Delta$ & $+772$ & $+519$ \\
 & L22 patch $\Delta$ & $+896$ & $+900$ \\
 & L27 patch $\Delta$ & $+896$ & $+4629$ \\
\midrule
\multirow{5}{*}{Janus-Pro}
 & L10 patch $\Delta$ & $+223$ & $-410$ \\
 & L16 patch $\Delta$ & $+1216$ & $-1262$ \\
 & L20 patch $\Delta$ & $+4856$ & $+6176$ \\
 & L24 patch $\Delta$ & $+4848$ & $+7158$ \\
 & L29 patch $\Delta$ & $+4848$ & $+7160$ \\
\midrule
\multirow{5}{*}{Emu3-Chat}
 & L4 patch $\Delta$  & $+6$   & $+270$ \\
 & L8 patch $\Delta$  & $+45$  & $+295$ \\
 & L16 patch $\Delta$ & $+350$ & $+352$ \\
 & L24 patch $\Delta$ & $+542$ & $+1612$ \\
 & L31 patch $\Delta$ & $+551$ & $+1669$ \\
\bottomrule
\end{tabular}
\caption{Prompt validation (71 test concepts). For Janus-Pro, late-layer patch improvement is large under both the \emph{Native} (instruction) and \emph{Completion} prompts, approaching the blank-image target rank under each. For Qwen2.5-VL, patch improvement around the critical gap layer remains large under both prompts, though its magnitude is prompt-sensitive at the final layer. Because lesioning was not re-run under the completion prompt, this table tests the robustness of patch improvement, not of the patch--lesion gap itself. For Emu3-Chat, the completion prompt yields substantial patch improvement already in the earliest layers (e.g.\ L4: $+270$ vs $+6$), unlike the instruction prompt.}
\label{tab:prompt-robustness}
\end{table}

\FloatBarrier
\section{Extended Token-by-Layer Patching and Narrow Gate Comparison}
\label{app:tokenlayer}

\begin{figure}[!htbp]
\centering
\includegraphics[width=\linewidth]{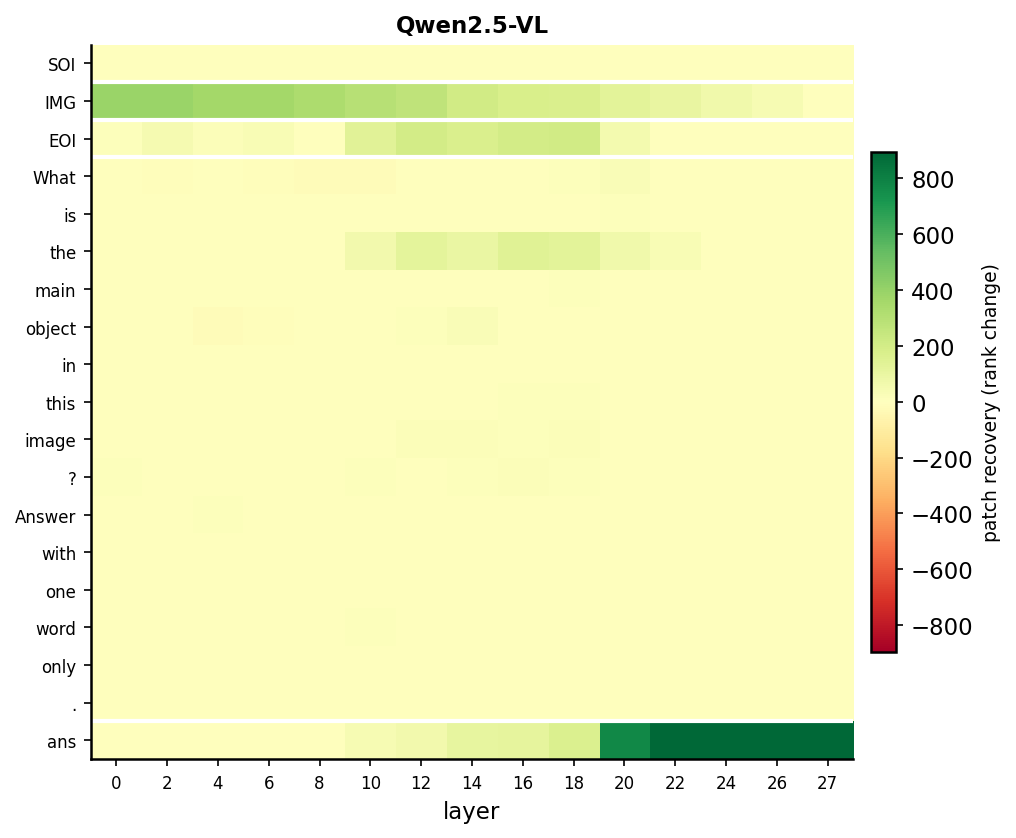}
\caption{Detailed token-by-layer patching: Qwen2.5-VL. Rows are token positions (SOI, IMG, EOI, individual prompt tokens, and the answer position) after removing pre-image and system tokens.}
\label{fig:token-qwen}
\end{figure}

\begin{figure}[!htbp]
\centering
\includegraphics[width=\linewidth]{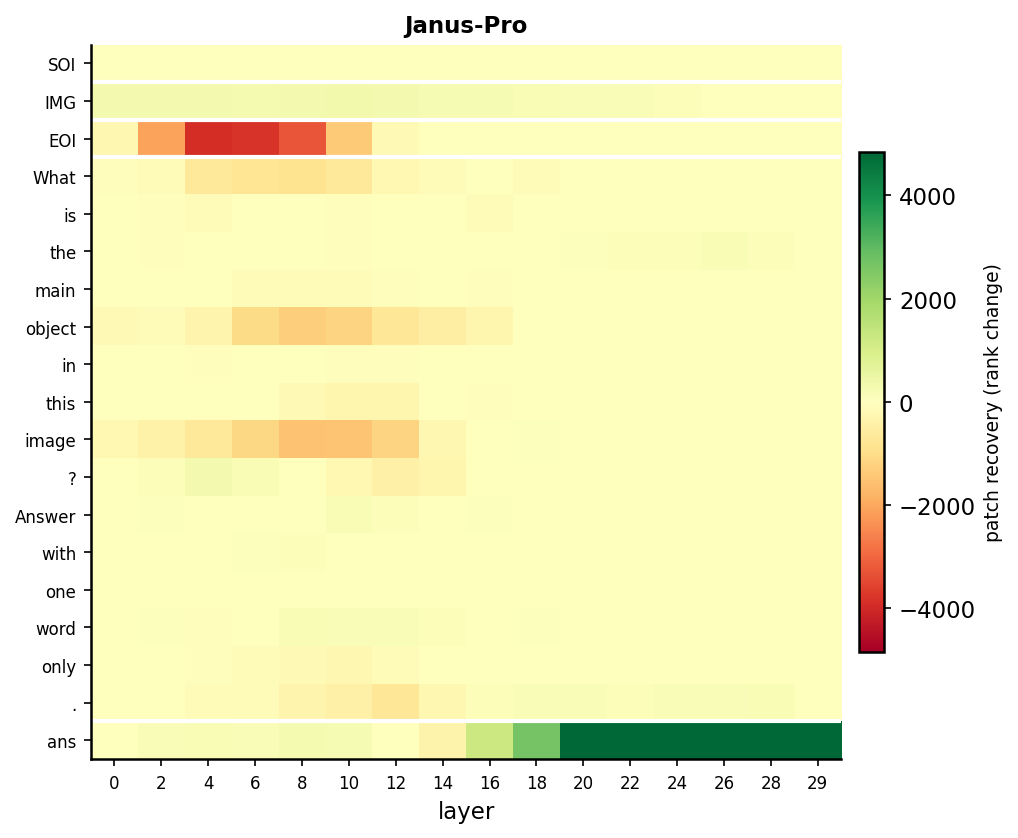}
\caption{Detailed token-by-layer patching: Janus-Pro. Rows are token positions after removing pre-image and system tokens.}
\label{fig:token-janus}
\end{figure}

\begin{figure}[!htbp]
\centering
\includegraphics[width=\linewidth]{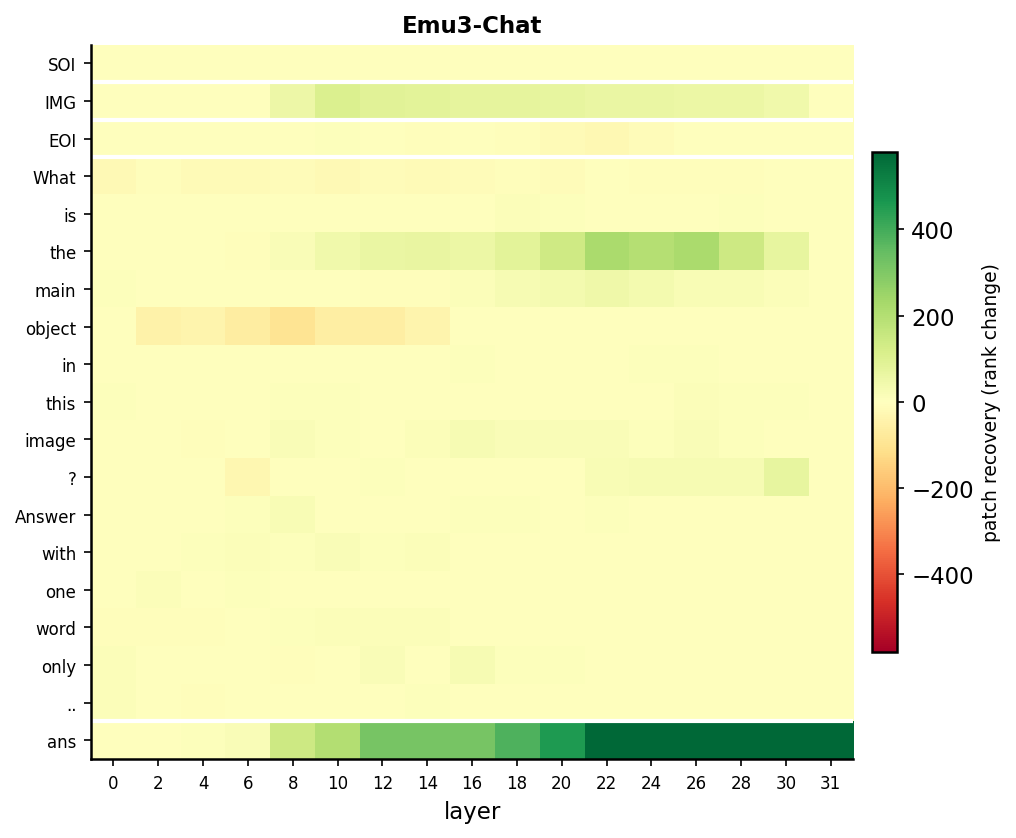}
\caption{Detailed token-by-layer patching: Emu3-Chat (19 concepts; diagnostic evidence). Rows are token positions after removing pre-image and system tokens.}
\label{fig:token-emu3}
\end{figure}

This appendix provides the extended token-by-layer diagnostics behind the compressed token-role figure in the main text (Figure~\ref{fig:tokenrole}). The main figure aggregates token positions into semantic roles for readability; the heatmaps below show the corresponding detailed token positions for each model. We also compare our real-to-blank \texttt{<EOI>} patching setup to the real-to-real \texttt{[EOI]} steering setup in the Narrow Gate. Figures~\ref{fig:token-qwen}, \ref{fig:token-janus}, and \ref{fig:token-emu3} show the detailed diagnostics for all three models.

\noindent\textbf{Interpretation.} The token-by-layer heatmaps show that image-token average, partial image-token patching, and answer-position patching follow similar layerwise recovery patterns, supporting the view that image tokens remain a recoverable source of visual information. However, post-image structural tokens such as \texttt{<EOI>} can produce negative improvement in the real-to-blank setting. This differs from the Narrow Gate's real-to-real steering setup. We interpret negative \texttt{<EOI>} patching not as evidence against a gate role, but as evidence that gate-token portability depends on surrounding visual context compatibility.

\FloatBarrier
\section{Interaction Summary Statistics}
\label{app:interaction-summary}

\Cref{tab:interaction-summary} reports the superadditive interaction at each
model's critical layer, summarized by both the median (used in the main text)
and the mean, together with the number of concepts for which $I_c > 0$.

\begin{table}[t]
\centering
\small
\setlength{\tabcolsep}{3.5pt}
\begin{tabular}{lrlrr}
\toprule
Model & Median $I$ & 95\% CI & Mean $I$ & $I_c\!>\!0$ \\
\midrule
Qwen2.5-VL & 832  & $[459,1522]$  & 4568 & 71/71 \\
Janus-Pro  & 4833 & $[2466,7741]$ & 7541 & 71/71 \\
Emu3       & 540  & $[326,987]$   & 2339 & 70/71 \\
\bottomrule
\end{tabular}
\caption{Superadditive interaction $I_c = \Delta_{C4,c} - \Delta_{C2,c} - \Delta_{C3,c}$
at each model's critical layer, over the 71 held-out test concepts. Positive values
are rank increases (damage). CIs are on the median (bootstrap over concepts, 10,000
resamples, percentile method). Means are 1.6 to 5.5 times larger than medians, reflecting the
right tail that motivates reporting medians; the last column counts concepts with
$I_c > 0$.}
\label{tab:interaction-summary}
\end{table}

\section{Prefix/Suffix Intervention Curves}
\label{app:prefixsuffix}

\paragraph{Setup and interpretation.}
The single-layer intervention in Experiment~1 caused little damage, because the subsequent layers could restore the visual information. We therefore extend the intervention to a contiguous window of layers, to measure how many layers, and which part of the network, must be covered in order to eliminate this recovery.
We use two interventions. Both act on a contiguous window of layers, but they differ in scope. In the \emph{image-token value} intervention, at each layer in the window we replace the value projections at the image-token positions with the corresponding values from the blank-image run. We do not overwrite
$Q$ and $K$, so the attention pattern at each layer is still determined by that layer's own hidden states; what changes is the content that is read. The result is that in these layers, any position that attends to the image reads blank-image content. In the \emph{answer-position attention-output} intervention, instead of modifying $Q$, $K$ and $V$, we replace the self-attention output at the answer position with the corresponding vector from
the blank-image run, after the attention computation is complete and before it is added back to the residual stream. Only this position is affected.

Suffix windows extend from a selected layer to the last layer; prefix windows extend from the first layer to a selected layer. The two are matched on the fraction of layers they cover, from a single layer up to the full depth. The vertical axis is $\Delta$rank divided by the full-blank $\Delta$rank, where the
latter is the damage caused when the state at the answer position is replaced entirely by the state from the blank-image run at the last layer (Qwen2.5-VL $+896$, Janus-Pro $+4848$, Emu3 $+551$). Each of the three panels uses its own vertical axis scale.

Two points need to be noted. First, the attention-output curve must equal $1$ at 100\%: when all layers are replaced, the final state at the answer position is exactly the state of the blank-image run, which is an identity by construction and not an experimental result. Second, because the two interventions differ in scope, the heights of the two curves cannot be compared across interventions; what can be compared is the contrast between prefix and suffix within the same intervention, because the number of covered layers is matched and the only difference is the direction of the window. All curves are based on the same 71 test concepts as Experiment~2. For the image-token value intervention, the prefix and suffix windows at 100\% cover the
same set of layers, and two independent runs give Qwen2.5-VL $+1493$ and $+1493$, Emu3 $+2612$ and $+2612$, and Janus-Pro $+4078$ and $+4078$.

\begin{figure*}[!htbp]
\centering
\includegraphics[width=0.98\textwidth]{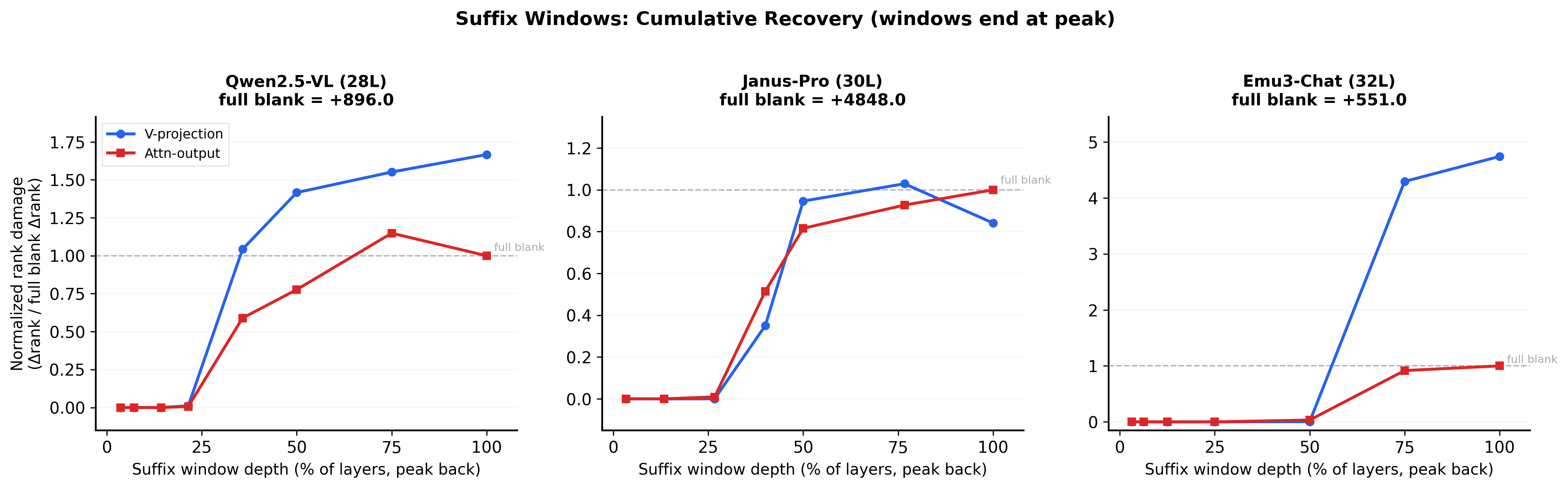}

\vspace{0.1em}

\includegraphics[width=0.98\textwidth]{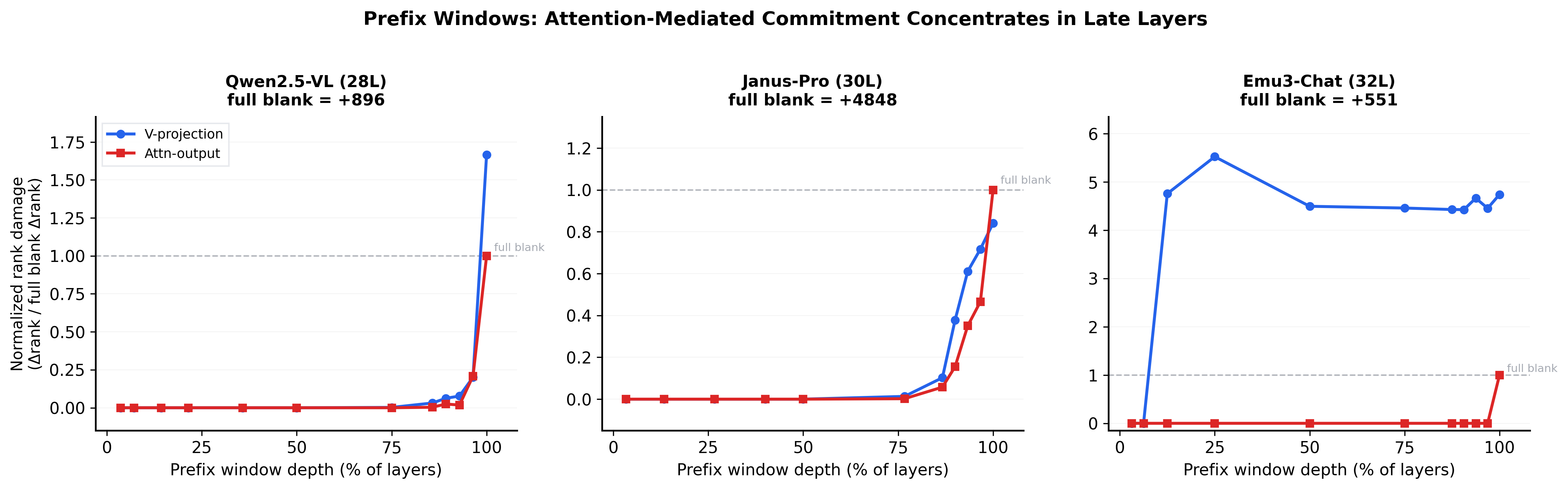}
\caption{Normalized suffix (top) and prefix (bottom) intervention curves.}
\label{fig:prefix-suffix}
\end{figure*}

Figure~\ref{fig:prefix-suffix} reports normalized suffix and prefix intervention
curves for all three models. For the attention-output intervention, damage
increases when the window covers later layers, consistent with a late-commitment view: earlier layers still have enough future computation to recover visual information from image-token pathways, whereas late interventions leave too little computation for recovery. The image token value intervention does not follow this pattern: in Emu3 the largest damage occurs at 25\% depth and then decreases, since replacing image-token values in early layers removes the visual content before it can enter the residual stream at all.

\section{Scaffold Decomposition}
\label{app:scaffold}

The low-rank subspace patching in Section~\ref{sec:compactness} measures how compactly the real-minus-blank difference can recover the target prediction. A concern is that recovered directions may capture prompt-template or format variance shared between real and blank runs rather than content-specific visual information. In our setup this concern is excluded by construction. All images have the same resolution, so the control image is identical for every concept, and so is the prompt; the blank-image answer-position state is therefore the same vector for all concepts at every layer. Mean-centering the real-minus-blank differences removes this constant, so the PCA directions are fit only to how the real-image answer states vary across concepts. We confirmed this numerically: the blank-image answer-position states have zero variance across concepts in all three models, so the blank-state PCA subspace that a scaffold-decomposition control would project out is empty, and its contribution to recovery is exactly zero for every $k$.

\section{Compactness Details}
\label{app:compactness}

\begin{figure}[!htbp]
\centering
\includegraphics[width=\linewidth]{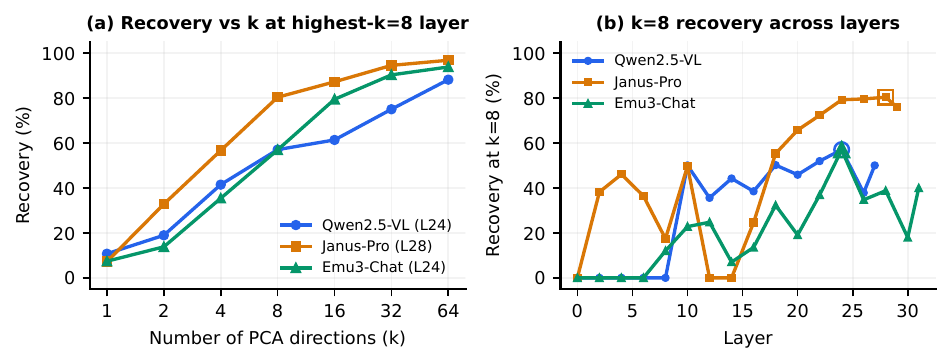}
\caption{Recovery as a function of PCA subspace dimensionality at each model's layer of highest $k{=}8$ recovery (left) and cross-layer $k{=}8$ trajectory (right). Complements the full heatmaps in Figure~\ref{fig:compactness}.}
\label{fig:recovery-vs-k}
\end{figure}

The full cross-layer compactness heatmaps are shown in main-text Figure~\ref{fig:compactness}. As a complementary view, Figure~\ref{fig:recovery-vs-k} shows recovery as a function of PCA subspace dimensionality $k$ at each model's layer of highest $k{=}8$ recovery, confirming that Janus-Pro reaches high recovery at small $k$ (compact), while Qwen2.5-VL requires more dimensions (diffuse), and Emu3 shows low early recovery, with recoverable structure emerging only in the middle-to-late layers (peaking at L24).

\section{Attention Details}
\label{app:attention}

\begin{figure*}[!htbp]
\centering
\includegraphics[width=0.95\textwidth]{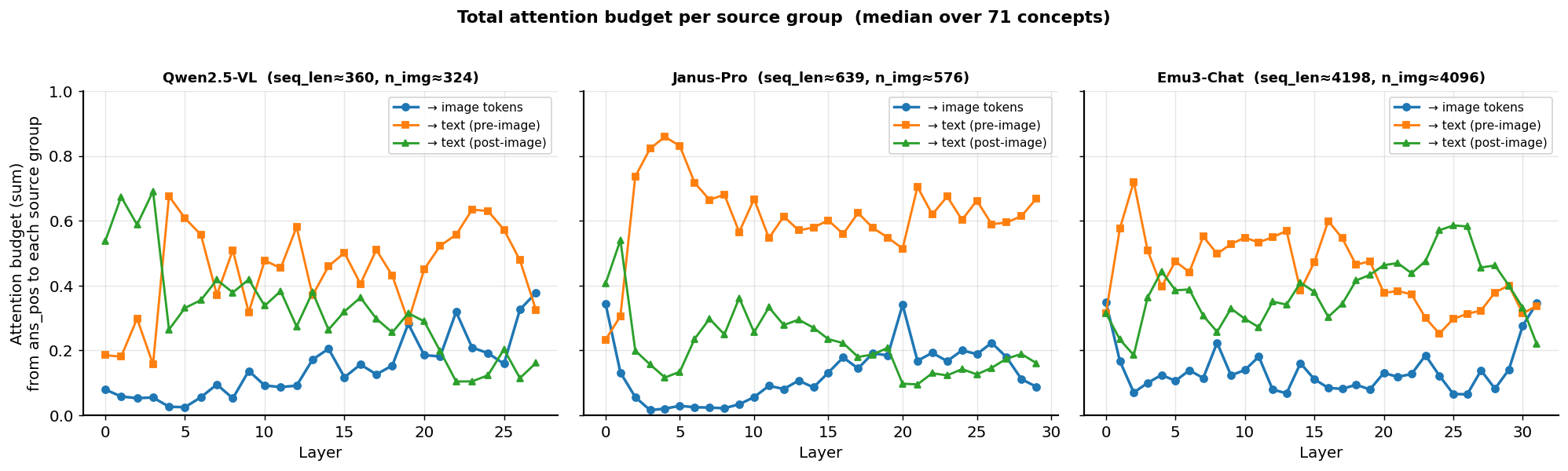}
\caption{Total attention budget per source group. Across all models and layers, attention to text tokens consistently exceeds attention to image tokens, even when image tokens contain recoverable visual information.}
\label{fig:attention}
\end{figure*}

Figure~\ref{fig:attention} shows the total attention budget by source group. Across all three models and across layers, the attention budget allocated to text tokens consistently exceeds that allocated to image tokens. At L0, image-token attention sums are 35.0\% for Emu3, 34.4\% for Janus-Pro, and 8.0\% for Qwen2.5-VL. Even at Qwen2.5-VL's peak image-attention layer, L27, image tokens receive 37.8\% while text tokens still receive 48.7\%.

\begin{figure*}[!htbp]
\centering
\includegraphics[width=0.98\textwidth]{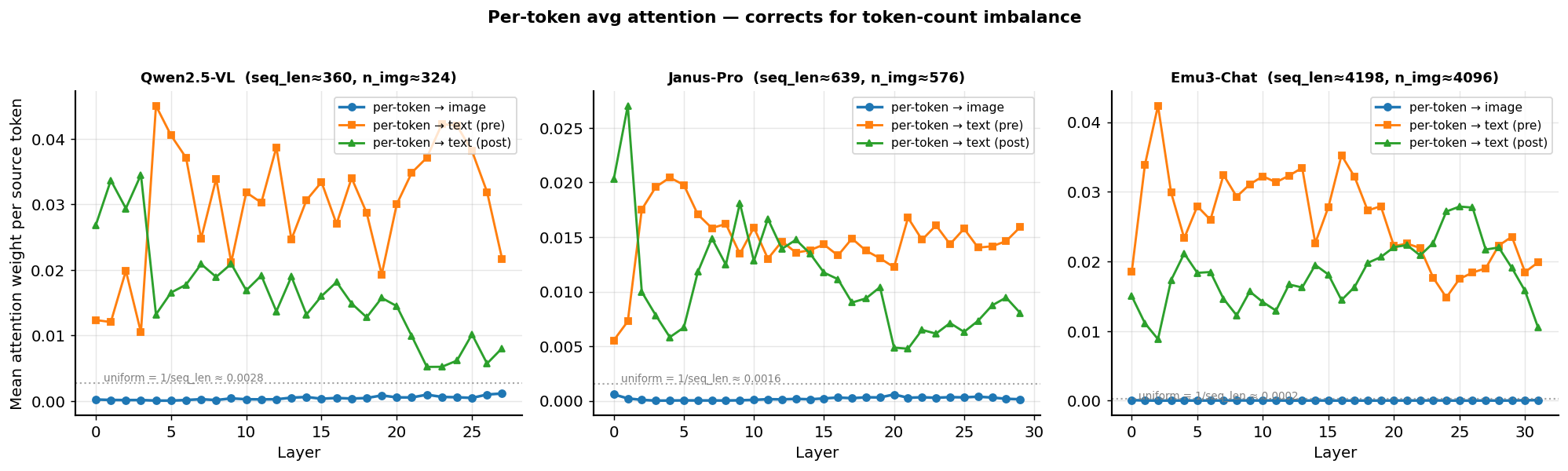}
\caption{Per-token-normalized attention allocation across layers, correcting for token-count imbalance.}
\label{fig:attention-appendix}
\end{figure*}

Figure~\ref{fig:attention-appendix} shows per-token-normalized attention, which corrects for token-count imbalance between image and text groups. Even after normalization, individual image tokens do not consistently receive higher attention weights than text tokens.

\section{Model and Experimental Details}
\label{app:details}

\paragraph{Model checkpoints.}
We use the following public Hugging Face checkpoints, all at 7B scale:
\begin{itemize}\sloppy
  \item Emu3-Chat:
    \texttt{BAAI/\allowbreak Emu3-\allowbreak Chat}
    (with \texttt{BAAI/\allowbreak Emu3-\allowbreak Vision\allowbreak Tokenizer}
    for VQ image tokenization), loaded with
    \texttt{trust\_\allowbreak remote\_\allowbreak code\allowbreak =\allowbreak True}
    and the original \texttt{Emu3\allowbreak Processor}
    from the \texttt{baaivision/\allowbreak Emu3} repository.
  \item Janus-Pro:\\
    \texttt{deepseek-community/Janus-Pro-7B}.
  \item Qwen2.5-VL:\\
    \texttt{Qwen/Qwen2.5-VL-7B-Instruct}
\end{itemize}
All models are run in \texttt{bfloat16} on a single A100 GPU, with attention/KV cache disabled (\texttt{use\_cache=False}) for hook-based extraction and patching. All experiments in this version were run on NVIDIA A100 GPUs, with \texttt{transformers} 4.46.3 for Emu3 and 4.57.6 for Janus-Pro and Qwen2.5-VL. Emu3-Chat and Qwen2.5-VL-7B-Instruct are released under the Apache-2.0 license; the Janus-Pro code is released under the MIT license and use of the model weights is subject to the DeepSeek Model License. All images are public-domain (CC0) THINGSplus images \citep{stoinski2024thingsplus} of THINGS concepts \citep{hebart2019things}, including the example in \Cref{fig:overview} (concept \emph{cat}).

\paragraph{Dataset and split.}
We use a curated subset of the THINGS object-image database \citep{hebart2019things}. Starting from 165 concepts spanning 9 categories, we apply a safety audit (removing concepts whose default candidate label is not a clean single-token answer for all three tokenizers under round-trip filtering), leaving 143 valid concepts. Three of them (\emph{oak}, \emph{sofa}, \emph{wardrobe}) have no THINGSplus image and are dropped, leaving 140. We split these into 69 build and 71 test concepts using a fixed random seed (42); this is the seed-42 split of the 143 concepts with the three dropped concepts removed. Unless otherwise stated, all main-text experiments use the 71 test concepts. For each concept we use its THINGSplus image, downscaled to $512{\times}512$ pixels (Lanczos resampling; the original images are square, 533--1600 pixels per side).

\paragraph{Prompt templates.}
All three models use the same one-word-answer question, ``What is the main object in this image? Answer with one word only.'', each wrapped in its native chat template:
\begin{itemize}\sloppy
  \item Emu3-Chat: the original \texttt{Emu3Processor} wraps the question as
    \begin{quote}\small\ttfamily\raggedright
      <bos>You are a helpful assistant.\ USER: <image-tokens> What is the main object in this image? Answer with one word only.\ ASSISTANT:
    \end{quote}
    with the answer position at the final token of this prompt; unlike the other two models, Emu3 builds its prompt through this processor rather than an \texttt{add\_\allowbreak generation\_\allowbreak prompt} chat template.
  \item Janus-Pro: the native chat template with the text ``What is the main object in this image? Answer with one word only.'', with \texttt{add\_\allowbreak generation\_\allowbreak prompt\allowbreak =\allowbreak True}.
  \item Qwen2.5-VL: the native chat template with the same one-word-answer question and \texttt{add\_\allowbreak generation\_\allowbreak prompt\allowbreak =\allowbreak True}.
\end{itemize}
The answer position is always the last input position before generation begins. Appendix~\ref{app:prompt} reports prompt-robustness results.

\paragraph{Image-token counts.}
Emu3-Chat $n_{\mathrm{img}}=4096$ out of $\mathrm{seq\_len}=4198$; Janus-Pro $n_{\mathrm{img}}=576$ out of $639$; Qwen2.5-VL $n_{\mathrm{img}}=324$ out of $360$.

\paragraph{Target tokenization and rank metric.}
For each concept label $c$, we enumerate up to six surface forms ($c$, $\texttt{`` ''}+c$, $c$\texttt{.capitalize()}, $\texttt{`` ''}+c$\texttt{.capitalize()}, $c$\texttt{.upper()}, $\texttt{`` ''}+c$\texttt{.upper()}), tokenize each with the model's tokenizer (\texttt{add\_special\_tokens=False}), and retain the first token of each variant. We apply a round-trip filter: a variant is kept only if decoding its first token back to text returns the original concept (case-insensitive). The robust rank is the minimum rank over all kept variants.

\paragraph{Layer selection.}
Layer choices are driven by two criteria: (i) the critical patch-lesion gap layer used in Section~\ref{sec:recovery} is the layer where median (patch improvement $-$ lesion damage) is largest, yielding Qwen L22, Janus-Pro L20, and Emu3 L28 (for Emu3 the median gap is nearly flat from L24 to L30, $+542$ to $+550$, with its maximum at L30; since the difference is negligible, we use L28 to avoid placing the intervention next to the final layer, and \Cref{tab:neighbor-recovery} gives the same result at L26, L28 and L30); (ii) the peak compactness layers used in Section~\ref{sec:compactness} are the layers with highest $k=8$ recovery, yielding Qwen L24, Janus-Pro L28, and Emu3 L24.

\paragraph{Compute.}
Per-layer sweeps on 71 test concepts take approximately 2--5 minutes per model per layer on a single A100. Full compactness heatmaps take roughly 30--60 minutes per model. The Emu3 token-by-layer diagnostic (Appendix~\ref{app:tokenlayer}) is restricted to 19 concepts due to memory cost (the 20 concepts of our original run, minus one without a THINGSplus image). All experiments in this version were run in the same software environment, so quantities shared across figures and tables agree (e.g.\ last-layer patch improvement is $+896$, $+4848$ and $+551$ for Qwen2.5-VL, Janus-Pro and Emu3 throughout).

\FloatBarrier
\section{Control Images}
\label{app:controls}

\begin{figure*}[!htbp]
\centering
\includegraphics[width=0.95\textwidth]{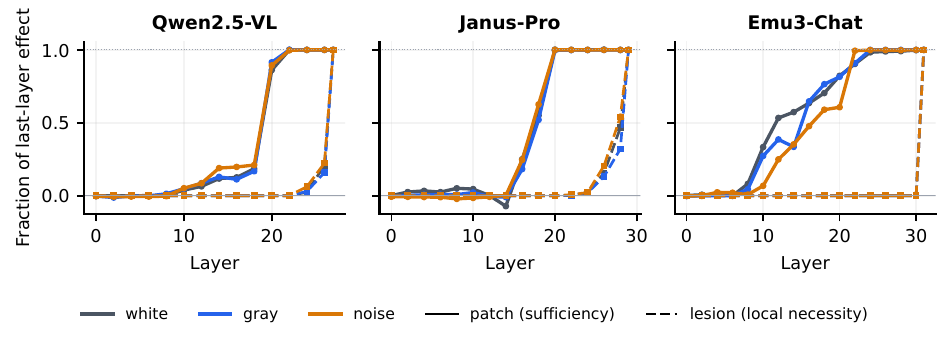}
\caption{Answer-position patching and lesioning under three control images. Each curve is divided by its own last-layer median, so that onsets can be compared across controls whose absolute rank changes differ; solid lines show patch improvement and dashed lines lesion damage (71 test concepts).}
\label{fig:control-images}
\end{figure*}

We repeat the answer-position patching and lesioning analyses of Experiment~1 with two additional control images: a mid-gray image (RGB 128) and an image of i.i.d.\ per-pixel Gaussian noise (mean 127.5, s.d.\ 50, clipped to $[0,255]$, fixed seed), each at the size of the real image. \Cref{tab:control-predictions} shows what each model predicts on each control: none ranks the target label first, and the predictions name the control itself (``paper'', ``None'', ``Noise'') or generic objects. \Cref{fig:control-images} and \Cref{tab:control-exp1} show that onsets, defined as the first sampled layer at which the median reaches 10\% of that curve's maximum, are nearly identical across controls; absolute magnitudes differ because the target is ranked lower on some controls than on others. Effects below the onset threshold can appear earlier: under the noise control, Janus-Pro shows median lesion damage of $+144$ at L22 (95\% CI $[+46,+433]$), and patching its answer state at L0--L12 worsens the target rank (under the white control, only at L14).

\begin{table*}[!htbp]
\centering\small
\begin{tabular}{llrl}
\toprule
Model & Input & Med.\ target rank & Most frequent top-1 (count/71) \\
\midrule
Qwen2.5-VL & real  & 1     & -- (varies by concept) \\
           & white & 896   & ``air'' (71) \\
           & gray  & 1012  & ``Square'' (71) \\
           & noise & 770   & ``Sky'' (71) \\
\midrule
Janus-Pro  & real  & 6     & -- (varies by concept) \\
           & white & 4901  & ``None'' (71) \\
           & gray  & 6611  & ``None'' (71) \\
           & noise & 18692 & ``Noise'' (71) \\
\midrule
Emu3-Chat  & real  & 0     & -- (varies by concept) \\
           & white & 551   & ``paper'' (71) \\
           & gray  & 689   & ``grey'' (71) \\
           & noise & 3923  & ``noise'' (71) \\
\bottomrule
\end{tabular}
\caption{Answer-position predictions on the real image and the three control images (71 test concepts). Because all images share one resolution, each control image is identical across concepts, so each model gives the same prediction for every concept. Target rank is the full-vocabulary robust rank (0 = top-1); under every control image the target is never ranked first.}
\label{tab:control-predictions}
\end{table*}

\begin{table*}[!htbp]
\centering\small
\begin{tabular}{llcccc}
\toprule
Model & Control & Patch onset & Lesion onset & Patch $\Delta$ at $\ell^\star$ [95\% CI] & Lesion $\Delta$ at $\ell^\star$ [95\% CI] \\
\midrule
Qwen2.5-VL ($\ell^\star$=L22) & white & L14 & L26 & +896 [+493, +1645]     & +1 [+0, +3] \\
                              & gray  & L14 & L26 & +1011 [+517, +2148]    & +1 [+0, +5] \\
                              & noise & L14 & L26 & +767 [+513, +1743]     & +1 [+0, +6] \\
\midrule
Janus-Pro ($\ell^\star$=L20)  & white & L16 & L26 & +4856 [+2466, +8293]   & +2 [+1, +6] \\
                              & gray  & L16 & L26 & +6578 [+2051, +9471]   & +3 [+1, +15] \\
                              & noise & L16 & L26 & +18684 [+5722, +29211] & +13 [+4, +101] \\
\midrule
Emu3-Chat ($\ell^\star$=L28)  & white & L10 & L31 & +546 [+326, +987]      & +0 [+0, +0] \\
                              & gray  & L10 & L31 & +689 [+497, +1442]     & +0 [+0, +0] \\
                              & noise & L12 & L31 & +3915 [+2480, +5810]   & +0 [+0, +0] \\
\bottomrule
\end{tabular}
\caption{Answer-position patching and lesioning under each control image. Onset is the first sampled layer (every second layer plus the last) at which the median reaches 10\% of that curve's maximum. Values at $\ell^\star$ (chosen under the white control, \Cref{sec:recovery}) are medians with 95\% bootstrap CIs (10,000 resamples).}
\label{tab:control-exp1}
\end{table*}

\begin{table*}[!htbp]
\centering\small
\begin{tabular}{llrrrrrrc}
\toprule
Model & Layer & PCA$_8$ & PCA$_8\!\perp$lab & PCA$_{64}$ & PCA$_{64}\!\perp$lab & Label span & Random span & Overlap$_8$ (chance) \\
\midrule
Qwen2.5-VL & L22 & 52\% & 48\% & 87\% & 82\% & 57\%  & 28\% & 14.8\% (12.4\%) \\
           & L24 & 57\% & 44\% & 88\% & 77\% & 99\%  & 52\% & 17.1\% (12.4\%) \\
\midrule
Janus-Pro  & L20 & 66\% & 32\% & 93\% & 55\% & 98\%  & 43\% & 21.9\% (10.3\%) \\
           & L24 & 79\% & 17\% & 97\% & 25\% & 100\% & 64\% & 25.5\% (10.3\%) \\
           & L28 & 80\% & $-3$\% & 97\% & 0\% & 100\% & 57\% & 18.5\% (10.3\%) \\
           & L29 & 76\% & $-5$\% & 96\% & $-1$\% & 100\% & 57\% & 16.8\% (10.3\%) \\
\midrule
Emu3-Chat  & L22 & 37\% & 30\% & 93\% & 78\% & 83\%  & 30\% & 13.6\% (10.8\%) \\
           & L24 & 57\% & 46\% & 94\% & 82\% & 95\%  & 39\% & 14.3\% (10.8\%) \\
           & L28 & 39\% & 24\% & 87\% & 56\% & 100\% & 51\% & 14.5\% (10.8\%) \\
\bottomrule
\end{tabular}
\caption{Recovery (median over 71 test concepts) when the blank run is patched with the real-minus-blank difference projected onto the top-$k$ PCA subspace (PCA$_k$), the same subspace with the label span removed ($\perp$lab), the label span alone, or a random subspace of the same dimension. Label-span dimension $m$ = 444, 421 and 444 and hidden size $d$ = 3584, 4096 and 4096 for Qwen2.5-VL, Janus-Pro and Emu3. Overlap$_8$: fraction of the PCA$_8$ subspace inside the label span, with the chance level $m/d$ in parentheses. L24 (Qwen2.5-VL, Emu3) and L28 (Janus-Pro) are the peak compactness layers; L29 is Janus-Pro's last layer.}
\label{tab:pca-unembed}
\end{table*}

\FloatBarrier
\section{PCA Subspace and Label Readout Directions}
\label{app:label-readout}

To test whether the low-rank recovery in \Cref{sec:compactness} simply reflects the labels' output directions, we define the readout direction of token $t$ as $r_t = W_U[t] \odot g$, where $W_U$ is the unembedding matrix and $g$ the weight of the final RMSNorm, normalized to unit length. The label span is spanned by the readout directions of all surface forms of all 140 labels. At selected layers we patch the blank run with the real-minus-blank difference projected onto (i) the top-$k$ PCA subspace, as in \Cref{sec:compactness}; (ii) the same subspace after projecting out the label span; (iii) the label span alone; and (iv) a random subspace of the same dimension as the label span. Recovery is computed as in \Cref{sec:compactness}. At Janus-Pro's last layer (L29), condition (ii) should recover little, since the patch then barely changes the label logits (the target's rank can still shift through the logits of other tokens); the observed $-5\%$ is consistent with this. Geometric overlap and functional dependence can differ: in Janus-Pro at L28 only 18.5\% of the PCA$_8$ subspace lies inside the label span, yet removing the span lowers recovery from 80\% to $-3\%$. Readout directions are a logit-lens-style approximation at intermediate layers, and these analyses use the white control only.

\end{document}